\documentclass[10pt,a4paper]{article}
\usepackage[T1]{fontenc}
\usepackage[utf8]{inputenc}
\usepackage{lmodern}
\usepackage[margin=2.5cm]{geometry}
\usepackage{microtype}
\usepackage{graphicx}
\usepackage{booktabs}
\usepackage{array}
\usepackage{enumitem}
\usepackage[hyphens]{url}
\usepackage[hidelinks]{hyperref}
\usepackage{amsmath}

\setlist{itemsep=2pt,topsep=4pt}
\newcommand{\code}[1]{\texttt{#1}}

\title{Is the Source Code There, and Does It Run?\\
Availability and Reproducibility in Robotics}
\author{Enric Cervera\\
\small Robotic Intelligence Laboratory (RobInLab)\\
\small Universitat Jaume I of Castell\'o, Spain\\
\small \texttt{ecervera@uji.es}\\
\small \href{https://orcid.org/0000-0002-5386-8968}{ORCID} $\cdot$
\href{https://ieeexplore.ieee.org/author/37324063300}{IEEE Xplore} $\cdot$
\href{https://scholar.google.com/citations?user=zrfmSbAAAAAJ}{Google Scholar}}
\date{December 2026}

\begin{document}
\maketitle

\begin{abstract}
Robotics papers increasingly say that their source code is available, but how many actually
point to it, whether it is still there, and whether it runs have not been measured at the
scale of a whole field. We present a census of the 42,495 papers published from 2016 to 2026 in the
two flagship robotics conferences, ICRA and IROS, and three IEEE journals, RA-L, T-RO and the
Robotics \& Automation Magazine, made with a workflow designed to be easy to repeat. Five full-text
searches of IEEE Xplore return 8,020 papers (18.9\%) that name a code host or a Google Sites
page. Scripts read their abstracts, arXiv versions, IEEE PDFs and project pages for the
link to the authors' own repository, with hand corrections: 5,835 papers (13.7\% of all) link their code.
The share grew from 3.4\% in 2016 to 20.6\% in 2025, when it reached 28.7\% at ICRA. Only 30\% of the links
are in the abstract; 45\% come from the full text. Of the 5,736 distinct repositories, 90\% hold code today, 6\% only
a README or pictures, and 2.5\% are gone; half of those with code on GitHub have no licence that GitHub
recognises. The shares are lower bounds: Xplore's index leaves out the first-page footnote where
many papers give their link. We rebuilt the code of 833 of these papers in Docker and ran a headless demo:
222 (27\%) ran with the expected output and 544 (65\%) built but could be verified only in part; only
48 came with a usable Docker setup of their own. Offered to the authors as pull requests, the
replications were confirmed by some maintainers and corrected by others. All data, scripts, copies
of the repositories and replication logs are public.
\end{abstract}

\section{Introduction}

Releasing the source code of a method is the simplest step towards letting others check and
build on it, and robotics has followed the rest of computer science in doing so more often. Yet
a statement such as ``code is available'' leaves three questions open. Can a reader find the
code? Is the repository still there, with code in it and a licence to use it? And does the code still
run, months or years after publication, when its dependencies have moved on?

Earlier studies answered these questions for samples: the papers of one conference and year
\cite{cervera2019try}, a set of repositories rebuilt in containers \cite{cervera2024run}, or
statistics of code release across communities \cite{zhou2024impact}. This paper measures them
for a whole field over eleven years. Its contributions are:
\begin{itemize}
  \item A census of the code linked by the 42,495 papers of ICRA, IROS, the IEEE Robotics and
  Automation Letters (RA-L), the IEEE Transactions on Robotics (T-RO) and the IEEE Robotics \&
  Automation Magazine (RAM), 2016--2026 (Sections~\ref{sec:method} and~\ref{sec:results}).
  \item A workflow that others can repeat: five searches exported by hand, one script, one flat table,
  and one file with every hand decision (Section~\ref{sec:method}).
  \item A record of where papers give their links, and of two blind spots in the publisher's
  full-text index (Sections~\ref{sec:links} and~\ref{sec:blind}).
  \item The state of 5,736 distinct repositories: existence, content, licence and activity
  (Section~\ref{sec:health}).
  \item Docker replications of 833 of these papers, with public logs, Dockerfiles and demos
  (Section~\ref{sec:replication}), offered to the authors as pull requests, whose replies validate and
  correct them (Section~\ref{sec:validation}).
  \item An open dataset and workflow, archived with a DOI, a browsable index of the papers, and
  copies of the repositories so that the code stays reachable (Section~\ref{sec:availability}).
\end{itemize}

In this work, we use the terms \emph{reproducible} and \emph{replicable} interchangeably, meaning that we use the same
code and data provided by the original authors.

\section{Related work}

Collberg and Proebsting \cite{collberg2016repeatability} examined 601 computer systems papers
and asked whether their code could be obtained and built, a ``weak repeatability'' test that our
replications extend to running a demo. In artificial intelligence, Gundersen and Kjensmo
\cite{gundersen2018state} scored 400 papers on how well they documented method, data and
experiments, and found that each factor was only partly documented. The NeurIPS 2019
reproducibility program combined a code submission policy, a reproducibility challenge and a
checklist \cite{pineau2021improving}. Across machine learning, robotics and control, Zhou et
al.\ \cite{zhou2024impact} found that the share of conference papers with released code at least
doubled from 2016 to 2021, and that high-impact papers were generally supported by open-source
code.

In robotics, a special issue of the Robotics \& Automation Magazine called for replicable and
measurable research \cite{bonsignorio2015toward}, and the magazine later introduced reproducible
articles (R-articles), whose code and data are part of the publication \cite{bonsignorio2017new}.
An earlier study of the code released with ICRA 2017 papers found that reusing it was far from
straightforward \cite{cervera2019try}, and a later one rebuilt robotics repositories in
containers to measure how reproducible they effectively are \cite{cervera2024run}. Docker images
with JupyterLab have been used to share ROS code interactively \cite{cervera2019roslab}, generative
AI has helped to write the container recipes of research repositories \cite{cervera2025genai}, a
graphical workflow has been proposed to reproduce robotics software in one click, together with a
count of ICRA and IROS papers with a GitHub repository found by searching their abstracts in IEEE
Xplore \cite{cervera2025oneclick}, and the reproducibility of repositories based on ROS~2 has
been examined \cite{cervera2026ros2}. Containers
have long been proposed as a vehicle for reproducible research \cite{boettiger2015introduction},
and the Robot Operating System \cite{quigley2009ros, macenski2022ros2} is the middleware whose
versions most often decide whether old robotics code still builds. Software Heritage
\cite{dicosmo2017software} archives public source code at large; our copies serve the narrower
purpose of keeping each paper's repository reachable from the paper's record.

\section{Data and method}\label{sec:method}

The workflow has five steps: count the papers, search for the candidates, find the link to each
candidate's own repository, open the project pages, and check the repositories. The first two are done by
hand in IEEE Xplore, and one script runs the other three. Every step writes a plain CSV file, everything fetched is
cached so that a rerun gives the same result, and the decisions taken by hand are kept in a
single file, one line per paper with the reason.

\subsection{Corpus and candidates}\label{sec:search}

The papers of each venue and year were counted in IEEE Xplore: 42,495 papers of ICRA, IROS, RA-L, T-RO
and RAM from 2016, the first year of RA-L, to 2026. The 2026 journal volumes are those published by December 2026.

A paper is a \emph{candidate} if Xplore returns it for at least one of five terms, searched in ``full
text \& metadata'': \emph{github}, \emph{gitlab}, \emph{bitbucket}, \emph{sourceforge} and
\emph{sites.google.com}. The first four are the usual code hosts. The fifth finds papers that
give only a project page, since Google Sites is the most common host of robotics project
pages whose address does not name a code host. The search results were exported as CSV (those of \emph{sites.google.com} for T-RO came from Xplore's API, which returns the same papers), and front matter without authors or abstract was
dropped. This leaves 8,020 candidates (Table~\ref{tab:corpus}). The search for \emph{github} returns
7,253 of them, and \emph{sites.google.com} adds 590 that no other term finds.

\begin{table}[t]
\centering
\caption{Papers, candidates (Section~\ref{sec:search}), papers that link their own repository
(\emph{With link}, Section~\ref{sec:linksmethod}) and papers whose repository holds code today (\emph{With
code}, Section~\ref{sec:healthmethod}), 2016--2026. Percentages are of the papers.}
\label{tab:corpus}
\begin{tabular}{lrrrr}
\toprule
Venue & Papers & Candidates & With link & With code \\
\midrule
ICRA & 13,304 & 2,827 (21.2\%) & 2,124 (16.0\%) & 1,887 (14.2\%) \\
IROS & 13,453 & 2,536 (18.9\%) & 1,873 (13.9\%) & 1,673 (12.4\%) \\
RA-L & 11,866 & 2,045 (17.2\%) & 1,440 (12.1\%) & 1,312 (11.1\%) \\
T-RO & 2,437 & 501 (20.6\%) & 350 (14.4\%) & 327 (13.4\%) \\
RAM & 1,435 & 111 (7.7\%) & 48 (3.3\%) & 45 (3.1\%) \\
\midrule
Total & 42,495 & 8,020 (18.9\%) & 5,835 (13.7\%) & 5,244 (12.3\%) \\
\bottomrule
\end{tabular}
\end{table}

\subsection{Finding the repository}\label{sec:linksmethod}

A candidate only names a code host somewhere in its text, often to cite somebody else's code. The link to
the paper's own repository was looked for in this order, and the first one found was taken:
\begin{enumerate}
  \item \emph{the abstract};
  \item \emph{the project page} that the abstract names;
  \item \emph{the arXiv version}, found by title and author for 3,922 candidates: its abstract and comments,
  then the project page they name;
  \item \emph{the full text}, in the arXiv PDF (3,290 read) or, when there is no arXiv version with a
  link, in the IEEE PDF (2,358 read); IEEE PDFs cannot be downloaded in bulk, so they were
  downloaded one by one by hand;
  \item \emph{the project page} that the full text names.
\end{enumerate}
In a PDF, links are read from the text before the references and from the link annotations. Most of
them point to other people's code, so a link is taken only if it scores at least two points and
leads clearly over the others. It gets one point for each of these: the sentence says that code is
available there; it says that the code is the authors' own; the link is on the first page; the repository is named after the paper;
an author owns it; it is the only repository in the text. It loses one if the sentence speaks of
someone else's code. On a project page, links labelled as code come first, and page
templates, common dependencies and the page's own source are skipped. Names broken by the PDF text are
completed from the owner's list of repositories.

The automatic picks were then reviewed, with four rules: (1)~a link to the paper's own code is kept even if the repository
no longer exists; (2)~a laboratory's general tool or library does not count unless the paper
says that its code is in it; (3)~the link must be given by the paper, its arXiv
version or its project page; (4)~hardware design repositories count, and dataset-only ones do not.
The review compared the picks with a list of links from an earlier, hand-reviewed version of this census. Papers on
which the two agreed were not read again; the others were settled from the decisions recorded there or by reading the paper.
The scripts picked a link for 5,690 papers, and 5,295 of these picks stand (93.1\%). They are 90.7\% of the 5,835 links in
the final list: the review changed 95 picks, rejected 300 and added 445 links that the scripts had missed.

\subsection{Checking the repositories}\label{sec:healthmethod}

The state of each repository was read on 28 and 29 December 2026, through GitHub's API and the
interfaces of the other hosts, without cloning. A repository is in one of these states: it holds code; it holds only a README or
pictures; only data; only design files; only compressed files; it is a web page; it is empty; or it is gone (deleted, private, or a wrong
address in the paper). For GitHub repositories the licence, last push, releases, stars and
archived flag were recorded too.

\subsection{Copies}

So that the code remains reachable if an original disappears, 5,282 of the 5,736 repositories have a copy in
a GitHub organization: forks, and mirrors of openly licensed repositories hosted elsewhere.
The copies keep their authors' licences and are snapshots, not kept in sync.

\section{Results}\label{sec:results}

\subsection{Code over time}

\begin{figure}[t]
\centering
\includegraphics[width=\linewidth]{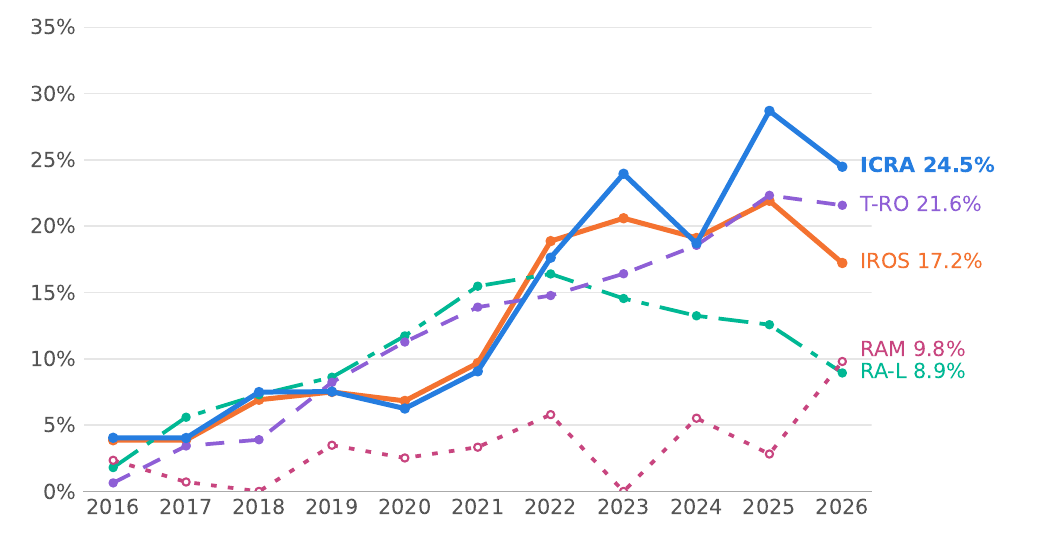}
\caption{Share of each year's papers that link their own code repository, by venue: ICRA and IROS
(solid), RA-L (dash-dot), T-RO (dashed) and RAM (dotted, open markers; 115--145 papers a year). The shares are lower
bounds, and the full-text index does not cover all years equally (Section~\ref{sec:blind}).}
\label{fig:trend}
\end{figure}

Figure~\ref{fig:trend} shows the share of each year's papers that link their own repository. Over all
venues it grew from 3.4\% in 2016 to 8.0\% in 2020 and 20.6\% in 2025, with 16.6\% in 2026. ICRA rises from 4.0\% in 2016 to 28.7\% in
2025 (24.5\% in 2026), IROS from 3.9\% to 21.9\% (17.2\%), and T-RO from 0.6\% to 22.3\% (21.6\%). RA-L
peaks at 16.4\% in 2022 and falls to 8.9\% in 2026. RAM stays below 6\% until 2026, when 14 of its 143 papers link
code. Part of this shape comes from the index and not from the authors (Section~\ref{sec:blind}): the jump of the
conferences in 2022 and the fall of RA-L should not be read as changes in practice alone.

\subsection{Where the links come from}\label{sec:links}

Table~\ref{tab:sources} gives the source of each link. The abstract supplies only 30\% of them (1,728).
Project pages add 1,246 and the arXiv records 222, and the full text supplies 2,639 (45\%): 1,291 from arXiv
versions and 1,348 from IEEE PDFs. The mix differs by venue. At the
conferences about two fifths of the links are in the abstract; at RA-L only 141 of 1,440 are, and at T-RO 16 of 350,
so a study that reads only abstracts would miss almost all journal code. Of the 8,020
candidates, 2,185 give no link of their own: they cite other people's repositories, promise
code that was never released, or have a project page with videos or data only.

\begin{table}[t]
\centering
\caption{Source of the repository link, by venue.}
\label{tab:sources}
\begin{tabular}{lrrrrrr}
\toprule
Source & ICRA & IROS & RA-L & T-RO & RAM & Total \\
\midrule
Abstract & 785 & 784 & 141 & 16 & 2 & 1,728 \\
Project page & 615 & 396 & 184 & 44 & 7 & 1,246 \\
arXiv record & 37 & 38 & 118 & 27 & 2 & 222 \\
arXiv full text & 397 & 337 & 433 & 121 & 3 & 1,291 \\
IEEE full text & 290 & 318 & 564 & 142 & 34 & 1,348 \\
\midrule
Total & 2,124 & 1,873 & 1,440 & 350 & 48 & 5,835 \\
\bottomrule
\end{tabular}
\end{table}

\subsection{What the full-text index misses}\label{sec:blind}

Xplore's search is reliable for abstracts: it returned 2,826 of the 2,828 papers whose abstract
contains \emph{github.com} or \emph{github.io}. It is not complete for the text. From the earlier version of the census, which
searched more widely, we know 1,003 more papers of these years that give a link to their code but that the five searches do not return.
With them the share would be at least 16.1\% instead of 13.7\%. The main causes are:
\begin{itemize}
  \item \emph{The first-page footnote is not indexed.} The footnote with the affiliations is where many
  papers, above all in RA-L, give their code link. This explains 555 of the 1,003 papers: 146 seen in the IEEE PDF, and 409
  inferred from the first page of the arXiv version. No search term can recover them.
  \item \emph{Numbered footnotes in ICRA and IROS papers are searchable only in some years.} Among papers whose
  PDF names the host only in a numbered footnote, the search returned 255 of 462 from 2016--2018 and 2022--2023,
  but 21 of 298 from 2020, 2021, 2024 and 2026. RA-L and T-RO do not show this gap.
  \item \emph{Other project pages.} In 174 papers the abstract gives only a project page whose address
  names none of the five terms.
\end{itemize}

\subsection{The state of the repositories}\label{sec:health}

The 5,835 links lead to 5,736 distinct repositories, 5,623 of them (98\%) on GitHub.
Table~\ref{tab:health} gives their state. Nine in ten hold code. Another 343 hold only a
README or pictures, and 118 of the repositories without code say that it will come. They
are more common in recent papers: 9\% of the links from 2025 and 2026 lead to an empty repository or one with only a README, against 3\%
of those from 2016--2021. Disappearance goes the other way: 143 repositories (2.5\%) are gone, 10\% of the links from 2016 and
2\% of those from 2025. Another 271 have moved, and their old address still redirects.

\begin{table}[t]
\centering
\caption{State of the 5,736 distinct repositories, 28 and 29 December 2026.}
\label{tab:health}
\begin{tabular}{lrr}
\toprule
State & Repositories & Share \\
\midrule
Holds code & 5,151 & 89.8\% \\
README or pictures only & 343 & 6.0\% \\
Gone (deleted, private or wrong address) & 143 & 2.5\% \\
Data only & 42 & 0.7\% \\
Design files only & 17 & 0.3\% \\
Web page only & 15 & 0.3\% \\
Empty & 15 & 0.3\% \\
Compressed files only & 3 & 0.1\% \\
Server did not answer & 7 & 0.1\% \\
\bottomrule
\end{tabular}
\end{table}

Holding code is not the same as being usable. Of the 5,064 GitHub repositories with code, 2,488 (49\%) have no
licence that GitHub recognises, so a reader often has no clear permission to reuse them; the most common licences are MIT (1,399), GPL-3.0 (385)
and Apache-2.0 (342). Few are maintained: 27\% had a push in the last year and 37\% none in the last three, although only 61 are marked as archived, and 8\% ever published a
release. The median repository has 14 stars. Python is the main language of 3,113 and C++ of 1,060.

\section{Docker replications}\label{sec:replication}

The questions so far are about whether code can be found and whether it is still
there. Whether it still
runs was tested by rebuilding it.

\paragraph{Method.} The repositories linked by the papers were cloned, and a heuristic triage of their imports and training scripts sorted them into those without a deep-learning framework, those that run neural-network
inference, those that train networks and those with no code. The first group was
attempted first, taking one repository per venue and year in turn, from ICRA, IROS and RA-L, and is almost finished; it accounts for 713 of the 833 papers. The others come
from the second group (44) and the third (75), and one was not triaged.
Each replication was carried out by an AI coding agent (Claude Code \cite{claudecode}) working on
one repository at a time under a fixed brief and a time box of about 90 minutes: write a
Dockerfile, or try the repository's own first; build the image; and write a headless,
self-terminating demo, based on the paper's own example where there is one, that prints a result.
Upstream files were never modified; the fixes needed for dependencies that had changed or
disappeared went into the Docker files. Three machines shared the work: a server that ran no training, a small computer for the
cheap repositories (71 papers), and a laptop with an NVIDIA RTX~3080 for those that need a GPU or
training (87 papers). On the laptop, released weights were evaluated where they answer the paper's
claim, and a network was trained only when they do not or none exist, with the paper's schedule if it
fits in a few GPU-hours and a reduced one otherwise. Each attempt ended
with one of the outcomes in Table~\ref{tab:replication} and a log of the steps, errors, fixes and
demo output, which was pushed with the Dockerfile and demo to a branch of the paper's copy; attempts with
nothing to run have no public log.

\begin{table}[t]
\centering
\caption{Outcomes of the Docker replications of 833 papers (826 repositories), as of 27 December 2026.}
\label{tab:replication}
\begin{tabular}{p{2.6cm}p{8.2cm}r}
\toprule
Outcome & Meaning & Papers \\
\midrule
Replicated & The demo built and ran with the expected output & 222 (27\%) \\
Partly replicated & The code builds, but only part could be verified (for example one dataset of several), or its numbers are far from the paper's & 544 (65\%) \\
Not replicable & Needs licensed software or specific hardware (Unity, Unreal Engine, HoloLens; firmware or CAD only), or holds no runnable code (a web page, missing data or method) & 56 (7\%) \\
Skipped & Turned out to be neural-network training & 9 (1\%) \\
Failed & A blocker could not be solved in the time box & 2 \\
\bottomrule
\end{tabular}
\end{table}

\paragraph{Results.} Replications were attempted for 1,119 papers, and 833 of them link the replicated repository
in this census. The other 286, from 2015 or with links that this workflow does not find, are left out of the counts. Of the 833 papers, 222 (27\%) were replicated and 544 (65\%) partly
replicated (Table~\ref{tab:replication}); only two attempts ended as a failure: a simulated legged
robot that fell within seconds of walking with every controller, and an exploration planner that
stopped after the first room. The replicated share mixes two criteria. Since 11 December the review
counts a run as replicated only if its numbers are close to the paper's or match the repository's
own reference results; before, a complete run with plausible output could be enough. Of the 316
papers done up to 10 December, 158 (50\%) were replicated, against 64 of the 517 done since
(12\%). The stricter review is the most likely reason for the difference. The earlier results were not
graded again, so 27\% is
probably an upper bound under the current criterion.

The cost of
getting there was high. Every one of the 766 attempts that built needed work beyond the README,
most often for unpinned or removed dependencies, expired package-signing keys, hard-coded paths
and interactive scripts; only 48 came with a Dockerfile or prebuilt image of their own that could be used. Of the attempts, 269 used ROS~1 and 49 ROS~2, 117 required a GPU, and 52 ran MATLAB code under GNU
Octave. A replication took a median of 65 minutes of work, and the resulting images have a
median size of 2.9~GB.

Of the 87 papers done on the laptop, 13 were replicated, 61 partly replicated and 13 were not
replicable. When the trained models were released, they often gave the paper's numbers. Most of
the partial results come from a training schedule that had to be cut, or from data or weights that
are no longer available, and most of the papers that could not be replicated have dead dataset
links or data available only on request.

A reader who wants to run one of these papers can start from a working
image and its log rather than from the original README.

\section{Validation}\label{sec:validation}

The replications were offered back to the authors, which made the maintainers reviewers of the
work. Since 8 December 2026, every replication that built (\emph{replicated} or \emph{partly
replicated}) is offered as a pull request to the upstream repository, in batches. The pull request
adds only the Dockerfile, the demo scripts and the replication log, and changes no existing file.
Its description states what did and did not reproduce, with numbers, and that an AI agent did the
work. Repositories that are archived or not on GitHub are left out. By 27 December, 597 pull
requests had been opened (168 for replicated and 429 for partly replicated papers, counting also the replications outside this census). Thirty-eight
were merged and seven closed; five of the open ones had comments or reviews from the maintainers.
Thirty-one maintainers or authors answered on GitHub, besides those who wrote by email, all of them
welcoming the work.

\paragraph{Confirmations.} The replications were confirmed on the authors' side as well. The
authors of a LiDAR SLAM method built the image and reran the demo themselves, obtaining an
absolute pose error of 0.078/0.162~m (rmse/max), ``close to your result and to the values in the
paper''. Another group ran its own 478-pair test on the pull request before merging it. In four
cases the pull request led the authors to revisit their repository: one added an interactive
demo and examples, another linked a simulation repository that was missing from its README, a
third published the paper's evaluation code, which had never been released, and a fourth fixed
three errors that the replication had found in the method's code.

\paragraph{Corrections.} The most useful replies found errors in the replication itself. One
author showed that our reimplementation of a baseline planner broke that baseline's own
assumptions, that a compatibility check missed obstacle cells because of discrete sampling, and
that the demo script ignored solver failures and could report a false pass. Another showed that
our summary counted reaching the goal (7 of 7 maps) as success although a strict collision check
failed on all 7, and that our line-of-sight check cut a corner. A third pointed out that the
replication had built the current ROS~2 branch, while the paper used the ROS~1 version. All of
these were corrected and rerun. One maintainer also noted that a repository linked from an RA-L
paper's PDF is not that paper's code but a tool the paper used, an error that neither the PDF scan
nor the hand review had caught; the link was removed from the census. Of the seven pull requests that were closed, four were declined for
maintenance reasons. One maintainer prefers pip and apt installs to a Dockerfile, one would not
keep a container that their CI does not build, one asked for the scripts to stay in our fork, and
one fixed the underlying problem in their own way. A fifth author found our results not comparable
with the paper, which used another sequence, voxel size and metrics, and two were closed without
comment.

\paragraph{Changes to the workflow.} The feedback changed how the replications are prepared. Code
scanners that maintainers run on pull requests (Codacy, SonarCloud) flagged the first files. Since
then the agent writes them so that such tools have nothing to flag: a non-root user, no
\code{exec} or \code{eval}, no unused imports and no fixed temporary paths. Before a pull request
is prepared, the agent checks the repository's contribution rules and CI. It runs the repository's
pre-commit hooks on the added files and flags any DCO or CLA requirement for the author to sign.
Pass criteria and strict checks are now reported separately, and baselines reimplemented for a
replication are checked against the original algorithm. The maintainers' replies also give the
census a check that it lacked: they know which paper a repository belongs to.

\section{Limitations}

\begin{itemize}
  \item \emph{Lower bounds, uneven in time.} A paper counts only if Xplore's index shows one of five
  terms. The index leaves out first-page footnotes, and numbered footnotes in some years of ICRA and IROS
  (Section~\ref{sec:blind}), so the shares are lower bounds, and differences between years and between
  venues mix changes in practice with changes in the index.
  \item \emph{The link review.} The scripts alone are right in 93\% of their picks and find 91\% of the
  final links. The review relied on an earlier list of links read by hand, and the papers on which the scripts and
  that list agreed were not read again, so an error common to both would remain.
  A new census without such a list would need more reading.
  \item \emph{Project pages.} Pages that no longer exist or are now private could not be read, and papers that
  give their link only there count as having none.
  \item \emph{Existence is not function.} The state of a repository tells whether files of code are there, not whether they are complete or run.
  Only the replications test whether code runs, and so far mostly for repositories without deep
  learning, which are not a random sample.
  \item \emph{Replication criteria.} ``Expected output'' was judged against what the repository's
  README or paper describes, by the agent and then in a review of its log; it is evidence that the code runs, not that it
reproduces every result of the paper. The criterion became stricter during the work
(Section~\ref{sec:replication}).
  \item \emph{Snapshots.} All data are as of December 2026. Repositories change, and the copies are
  not kept in sync.
\end{itemize}

\section{Data and code availability}\label{sec:availability}

{\sloppy
The workflow, its results with all hand decisions, the dataset (without
IEEE's abstracts) and the replication results are public in the repository
\url{https://github.com/OpenSourceRoboticsRepos/osrr-workflow}, archived on Zenodo
\cite{osrr2026zenodo}. The code is released under the MIT licence and the data and
documentation under CC BY 4.0. The papers can be searched and filtered at
\url{https://opensourceroboticsrepos.github.io/}, which also shows where each link was found, the
state and licence of the repository, and each paper's replication status with a link to its log. The copies
of the repositories are in the GitHub organization
\url{https://github.com/OpenSourceRoboticsRepos}, and each replication's Dockerfile, demo and log
are on the branch \code{osrr-replication} of the corresponding copy. To repeat the workflow from
the start, the five IEEE Xplore searches must be made again, by hand or with a script that uses Xplore's API and a free key, as the abstracts are not
redistributed, and the IEEE PDFs must be downloaded by a reader with access.
\par}

\section*{Use of AI tools}

Most of the workflow was run by an AI coding agent, Claude Code \cite{claudecode} (Anthropic),
under the author's supervision: it wrote and ran the scripts, reviewed the link picks against the four rules set by the author, performed the Docker replications as described in
Section~\ref{sec:replication}, and drafted this manuscript from the project's documentation. The
author defined the study, the workflow and the rules, counted the papers, ran the Xplore searches, downloaded the IEEE PDFs, checked the
results and takes full responsibility for the content.

\end{document}